\documentclass{article}

\usepackage{graphicx}
 \usepackage[preprint]{neurips_2026}

\usepackage[utf8]{inputenc}
\usepackage[T1]{fontenc}
\usepackage[hidelinks]{hyperref}
\usepackage{url}
\usepackage{booktabs}
\usepackage{amsfonts}
\usepackage{nicefrac}
\usepackage{microtype}
\usepackage{xcolor}
\usepackage{caption}
\title{GMAtari: An Atari Benchmark With Standardized Interface and Evaluation}

\author{%
  Shibhansh Dohare \\
  Keen Technologies\\
  \texttt{dohare@keenagi.com} \\
  \And
  Gloria Kennickell \\
  Keen Technologies\\
  \texttt{gloria@keenagi.com} \\
  \And
  Rex Asabor \\
  Keen Technologies\\
  \texttt{rex@keenagi.com} \\
  \And
  Joseph Modayil \\
  Keen Technologies\\
  Openmind Research Institute\\
  \texttt{modayil@keenagi.com} \\
  \And
  John Carmack \\
  Keen Technologies\\
  \texttt{johnc@keenagi.com} \\
}

\begin{document}

\maketitle

\begin{abstract}
The Arcade Learning Environment (ALE) is a canonical environment for reinforcement learning research, with substantial work centered on 400k- and 200M-frame regimes. However, published results are often not directly comparable due to differences in environment configuration, training protocols, and statistical analysis. We introduce GMAtari, a benchmark designed to accelerate the development and reliable evaluation of algorithms that learn from a single stream of experience. We invert the conventional agent-environment relationship by introducing a standardized interface where the benchmark harness calls the agent and drives environment interaction. The harness is implemented in a single file with minimal software dependencies and ensures consistent environment interaction, logging, and scoring across agent implementations. We define single-game performance as the average reward per minute during learning, without separate testing phases. We aggregate performance across 32 Atari games using the geometric mean (GM), which weights proportional improvements equally across games and makes human normalization unnecessary. We compare six open-source reinforcement learning agents at 400k and 2M frames. We also show that, in our experiments, statistically reliable confidence intervals can often be obtained with as few as four independent runs per game. The benchmark is available at \url{https://github.com/Keen-Technologies/atari_benchmark}.

\end{abstract}

\section{Introduction}

Benchmarks serve a major role in accelerating the development of modern machine learning (ML) systems. Originally, these benchmarks would consist of a fixed dataset, such as ImageNet (Deng et al., 2009), that  support a train/test split, and the purpose was to communicate the performance of different learning algorithms when presented with the same data.  
Modern forms of training rely on internet scale data, which prevents a clear train/test split. 
Moreover, people have discovered that systems trained on modeling text and images at this vast scale are able to transfer quickly to novel tasks that were not explicitly present in the training data, commonly outperforming ML methods trained solely from the limited available in-domain data (Brown et al., 2020).
Many benchmarks have since shifted to the objective of sharing the performance differences of trained systems, so individuals can assess the performance of the trained systems for their own use cases.
Such benchmarks are not concerned about the mechanisms that lead to higher performance, so final performance can be from a combination of both interactive human guidance and algorithmic components.

Benchmarks continue to serve a useful role in the development and dissemination of new reinforcement learning (RL) algorithms. These RL benchmarks still serve the original role of sharing the performance of the learning algorithms instead of sharing the performance of the final trained policy. A core attribute of policy learning with RL is that the underlying data distribution will shift during learning, making the use of a fixed dataset inadequate for capturing the full learning dynamics. For practitioners of empirical reinforcement learning who want others to be able to easily replicate their work, this has led to the use of simulations for benchmarks.  

Many modern RL papers use the Arcade Learning Environment (ALE) for a suite of challenging RL problems over discrete actions. Evaluation with the ALE has undergone several iterations over more than a decade of research progress. As is common in machine learning, the benchmarks have spurred researchers to make progress on new systems and plug holes in older evaluation methods. 
Some landmark revisions in using the ALE as a benchmark include its introduction~(Bellemare et al., 2013), the ability to learn good policies with deep reinforcement learning~(Mnih et al., 2015), a standard problem interface with OpenAI Gym~(Brockman et al., 2016), a revision to fix issues with the benchmark (Machado et al., 2018), and the focus on faster learning algorithms with Atari 100k~(Kaiser et al., 2020).

We have benefited from these past works, but desire to revisit and revise some past design choices based on our experience. We designed this benchmark to evaluate algorithms for efficiency in learning from a single stream of experience, with reliable low-variance aggregate results being a core attribute. Some of our design choices have been influenced by learning on Atari in the real world (Javed et al., 2026). Other benchmark choices come from observing the sensitivity of open source agent implementations to small variations of the evaluation configurations, meaning that past numbers are difficult to reliably replicate over time. By confronting these multiple issues directly with a revised design, we hope the proposed benchmark harness can accelerate algorithmic progress across multiple research groups.

\section{Benchmark Design}

A reinforcement learning benchmark should encourage progress on a core challenge problem. 
A core challenge for reinforcement learning is to find algorithms that can learn efficiently from a single stream of experience. 
We observe the efficiency of biological learners including children learning new console games in hours and animals learning in the wild.
The simplest form of this challenge is when the learner starts with no prior domain experience, so we have chosen that focus for our proposed benchmark.
Also inspired by biological learners in the real world, we want learning algorithms that perform well without relying on artificial breaks for episodes ending and resetting. 
Episodic problems are already well-studied in reinforcement learning, but there is less study how agents can continue to adapt without assuming the external environment can pause, stop, or restart for the agent's convenience.  Switching from an episodic view to an unbroken stream of experience requires changes to the typical use of Atari game scores.

A benchmark must also be beneficial for individual researchers. A good benchmark should allow rapid evaluation on algorithmic ideas in a manner that is relevant and reliable.  If the problems in the benchmark are too simple, then the algorithmic results may not be relevant to real world problems that have more complexity. If the benchmark results have high variance, researchers lose confidence in its reliability. Taking both factors into account, our proposed benchmark combines scores from 32 Atari games into a low variance geometric mean, which inspires the benchmark name of GMAtari.
Our choice of 32 games is also a practical one as modern GPU nodes have 4 or 8 GPUs, and 32 is a multiple of both, enabling efficient node usage.

\subsection{Fast Learning From a Single Experience Stream}

The goals for research with the Arcade Learning Environment have shifted multiple times over the years.  The initial goals were to demonstrate any significant reinforcement learning on a suite of visually complex domains (Bellemare et al., 2013).  After learning algorithms could approach human performance on multiple games with deep RL algorithms (Mnih et al., 2015), the focus shifted to reliable algorithm improvements across most games (Hessel et al., 2018), and then tackling hard exploration games (Badia et al., 2020).  One long-standing direction is the development of faster reinforcement learning algorithms. Kaiser et al.~(2020) suggested a focus on faster learning algorithms with performance evaluated at $400{,}000$ frames (also called Atari100k, as new decisions are commonly made every 4 frames).  

We embrace this focus on fast learning as a relevant objective within the real world, but we observe additional constraints for learning directly from the real world.
In particular, GMAtari focuses on learning from a single stream of experience.
It does not support parallel environments or vectorized rollouts.
The benchmark harness requires a single, sequential stream of interaction. 
Agents evaluated under the benchmark harness protocol must not use parallel environments or vectorized rollouts to collect additional environment experience.

\subsection{The Environment-Agent Interface in GMAtari}
The current convention for the agent-environment interface in reinforcement learning benchmarks is for the agent to call the environment.
In popular libraries like Gym (Brockman et al., 2016), the agent calls the environment with a function call interface \texttt{env.step(action)}, which advances the environment by one time step and returns the next observation, the reward, a termination signal, and auxiliary information.  This is also encoded directly in the environment interface of the modern Gymnasium library (Towers et al., 2025).
The same implementation style is used across libraries such as DeepMind Control Suite (Tassa et al., 2018) and Stable Baselines (Raffin et al., 2021), among others.

We advocate for a different interface, where the benchmark harness calls both the agent and the environment and controls the data exchange between them.  This style of interaction was previously used in the reinforcement learning community, for example with RL-Glue (Tanner and White, 2009).  A core benefit is that the agent and environment are clearly separated, with the evaluation having an unobstructed view to all the information being exchanged.  
As a practical matter, this means that switching environments between physical and simulated variants, or switching agent codebases, is easy without modifying the evaluation mechanism or the environment. It also means that the evaluation harness is separate from all environment and agent dependencies.  We provide a harness with minimized library dependencies. Thus, the benchmark harness does not conflict with the libraries needed by the agent or the environment, and the benchmark harness can ensure that it is independent of random seed choices of the agent or the environment.  We find the  benefits of this revised interface to be strong enough to override the current prevailing convention. 

As a practical matter of our benchmark harness interface, the learning agent is in full control of how to process intermediate observations, even when the agent is designed to make new decisions every four frames.  
This additional control enables more agent flexibility than the current recommended ALE interface (Gymnasium ALE v5), which returns only every fourth emulator frame and so blocks preprocessing consecutive emulator frames, as well as more flexible designs.
Researchers who want to access the larger space of agent designs then have to reach beyond the default interface, but will also lose the shared approach for reporting results. Our benchmark interface allows a cleaner separation between environment choices and agent choices.

The benchmark harness standardizes evaluation of algorithms developed by different research groups.
Atari results often use training and analysis code that varies across implementations. 
Differences in environment handling, timing, logging, and scoring can make results difficult to compare.
GMAtari's benchmark harness owns the environment, the environment-agent interaction loop, the logging, and the scoring.
This shared harness standardizes evaluation across agents.
The benchmark harness itself depends only on python libraries for the Arcade Learning Environment (Bellemare et al., 2013) and NumPy.
The harness keeps its dependency surface small so that its behavior does not depend on a particular machine-learning framework. 
Learning algorithm implementations are free to depend on any external software libraries.

We include sticky actions (Machado et al., 2018) in the benchmark harness.
Sticky actions introduce stochasticity in the otherwise deterministic environment.
The benchmark harness does not use ALE's internal sticky action implementation.
Rather, sticky actions are applied explicitly by the harness at the 60 Hz emulator-frame level.
On each frame with a fixed probability (0.25), the benchmark harness repeats the previously executed action,
otherwise the action provided by the agent is executed.
Sticky action randomness is owned by the benchmark harness rather than the agent or the ALE.
This keeps actual action execution visible to the benchmark harness, and it allows the harness to control the random number seeds which are provided separately to the agent and the environment.

\subsection{Using Reward Per Minute Instead of Episodic Score For Individual Games}
We define the per-game score in the benchmark harness as reward per minute over the final 400k frames.
Evaluation happens during learning interaction, with no separate policy evaluation phase.
Computing a reward average over a window of frames ensures that partial episodes are included rather than discarded because an episode did not complete before the budget ended.
Note that reward per minute is a specific scaling of the reward rate.
We could have chosen reward per second or reward per hour, but we chose reward per minute because it is more human-readable than the other two choices.

The benchmark score in GMAtari is calculated during the learning interaction, and no separate test phase is used for evaluation. However, some prior work has used a separate test phase to evaluate RL agents. To  support comparison with prior work that reports results using a dedicated test phase, the benchmark harness provides an option to evaluate the agent separately from learning.
In this mode, the agent performs only inference, with no learning.
The benchmark metrics do not use these test episodes.

Historically, RL agents have been evaluated on the sum of reward obtained during an episode.
Our shift to maximizing reward rate, specified as reward per minute, rather than episodic return highlights our shift from episodic to continuing reinforcement learning (Sutton and Barto, 2018, Chapter 10).
Changing the objective to reward rate changes the optimal policy in some games, 
but the games remain valid as continuing reinforcement learning environments. 
Switching to reward rate can mitigate the concern of agents that find a game exploit which allows accumulating points while avoiding termination.
Using the reward rate also removes confusion around the use of discount factors in the agent serving as a separate objective from the episodic game score objective that is commonly reported.  With the adoption of a non-episodic objective, the discount factor serves solely as a solution side mechanism and is not part of the problem specification.

The use of this non-episodic objective requires some additional attention because Atari games are episodic.
We include the game boundary in the agent's experience stream, so agents may continue to use it. The agent is free to ignore game boundaries, which means learning algorithms can bootstrap past game boundaries. 
The switch to the continuing setting also means that agents will not observe the last frame of a terminating game. 
An agent's experience across the boundary consists of the penultimate frame of the previous game, the action selected, the reward received, and the starting frame of the next game. 
The terminal observation is omitted because it is not actionable and no reward follows it.
For the software interface, the agent receives the same method call on every frame, with an image observation, a reward, and an (ignorable) end of episode marker. 
Additionally, the benchmark harness enforces environmental game restarts when no non-zero reward has been observed for 5 minutes ($18{,}000$ frames) as suggested by Toromanoff et al.~(2019).  This restart is also signaled by an end-of-episode marker.
This threshold is adequate for learning in our selection of Atari games, but may not be appropriate for all ALE games.

\subsection{Algorithm Evaluation with the Geometric Mean of Per-Game RPM Scores}

The choice of how to aggregate performance in ALE has drawn considerable attention over the years.  The combination of high variance in some RL algorithms and extended runs lasting for multiple days or weeks has run into pragmatic conflicts with the standard statistical practice of using many independent runs to increase confidence in a published result. 
Concerns are also common with standard score aggregations with ALE (mean, median, IQM), which are often sensitive to only a handful of a large collection of games (Agarwal et al., 2021, Patterson et al., 2024).
The lack of confidence applies not just to published results, but also to researchers who would like to investigate many algorithmic possibilities without exhausting their available computational budget or their patience by chasing after statistical noise. 
We propose an approach that has low benchmark score variation across repeated experiments without requiring many seeds on many games.

The agent's final score on GMAtari is obtained by aggregating per-game (RPM) scores using a geometric mean (GM) across 32 games.
The geometric mean has a useful property that performance improvements in playing any game have the same effect on the geometric mean.
More concretely, increasing the score in any game by $10\%$ (a factor of $1.1$) increases the geometric mean by a factor of $1.1^{1/32}$, regardless of the game.
This is useful for Atari games, where per-game scores can range from $2.0$ in games like Robotank to over $25{,}000$ in games like Yars Revenge.
Directly adding per-game scores is not useful, as high-scoring games completely dominate.
For example, if we add per-game scores directly, a $10\%$ improvement in Robotank will increase the aggregate by only $0.2$, but a $10\%$ improvement in Yars Revenge will increase it by $2{,}500$.
A summary of the full GMAtari protocol is given in Table \ref{tab:protocal}.

From a game design perspective, the geometric mean is a more natural way to aggregate scores across different games than the arithmetic mean.
We observe that games are generally designed so that a "good" action in different games increases the score by a similar percentage, not the same absolute value.
For example, a good action could double the score from $2.0$ to $4.0$ or from $25{,}000$ to $50{,}000$ in two different games.
But it does not make sense to increase the score by the same absolute value, i.e., from $2.0$ to $4.0$ and $25{,}000$ to $25{,}002$.
The geometric mean ensures that increasing the score by the same percentage across different games has the same effect on the aggregate.
It does not matter whether the score in one game goes from $2.0$ to $4.0$ or from $25{,}000$ to $50{,}000$.

The geometric mean only remains informative if none of the games have negative scores.
For this reason, we exclude any games with negative rewards from our set of 32 games.
Similarly, the geometric mean will not be useful if any game has a score of 0, as it will make the geometric mean 0.
We floor the RPM scores at 1.0.
Good agents have a score well above 1.0 in our full set of 32 games (see Table~\ref{tab:bbf-variance}), so the floor of 1.0 is almost never encountered.

A common technique for calibrating game scores to similar scales is to first subtract the scores obtained by a random agent and then divide by scores obtained by some humans minus random agent score (Hessel et al., 2018). 
This process is often called "human normalization".
The division in human normalization becomes irrelevant with the geometric mean because multiplying by any constant scales the geometric mean by the same factor, regardless of the actual score.
Because the division by human minus random agent scores does not change the ranking of different agents, we do not use human normalization for evaluating algorithms on GMAtari.

\begin{table}[t]
  \caption{GMAtari Protocol Summary.
  }
  \vspace{5pt}
  \label{tab:protocal}
  \centering
  \begin{tabular}{l}
    \toprule
    \textbf{Problem Setting Specifications:}\\
    Single stream of experience (no parallel/vectorized rollouts)\\
    Fixed 32-game set (see Table \ref{tab:bbf-variance}), does not include hard exploration games \\
    Benchmark harness defined episode boundaries and forced-reset conditions \\
    60 Hz emulator rate, 1 minute = 3600 emulator frames\\
    Sticky actions: 0.25 probability, applied by the benchmark harness at the 60 Hz frame level\\
    Agent observations are full 210$\times$160 RGB frames and actions are the full set of 18\\ 
    \midrule
    \textbf{Evaluation Protocol:}\\
    Learning interaction only (no separate evaluation phase)\\
    Single game metric is reward per minute (RPM), floored at 1.0 \\
    Benchmark Score: geometric aggregation of RPM across games and seeds (see Equation \ref{eq:benchmark-score})\\
    Score window: last 400k frames \\
    Confidence Interval: 95\% Student's t confidence interval can be used (see Equation \ref{eq:benchmark_score_ci})  \\
    Reporting Scores: Benchmark Score [Confidence Interval] (see Table \ref{tab:gm} for convention) \\
    \bottomrule
  \end{tabular}
\end{table}

\section{Evaluating Existing RL Algorithms }
A natural first question arises when we move from episodic return to reward rate:
Does reward rate provide an adequate indication of learning in Atari games?
It is possible that the reward rate plateaus during early learning and does not provide an indication of learning in the long run across games.
We first investigate whether the reward rate asymptotes during early learning.
We examined the behavior of an implementation of Rainbow~(Hessel et al., 2018) from the open source Dopamine repository~(Castro et al., 2018).
We trained a Rainbow agent for 200M frames to examine if its reward rate plateaus at any point.
We used the default hyperparameters for the Rainbow agent and ran 4 independent runs for each of the 32 games, for a total of 128 runs.

\begin{figure}[t]
  \centering
  \includegraphics[width=0.8\linewidth]{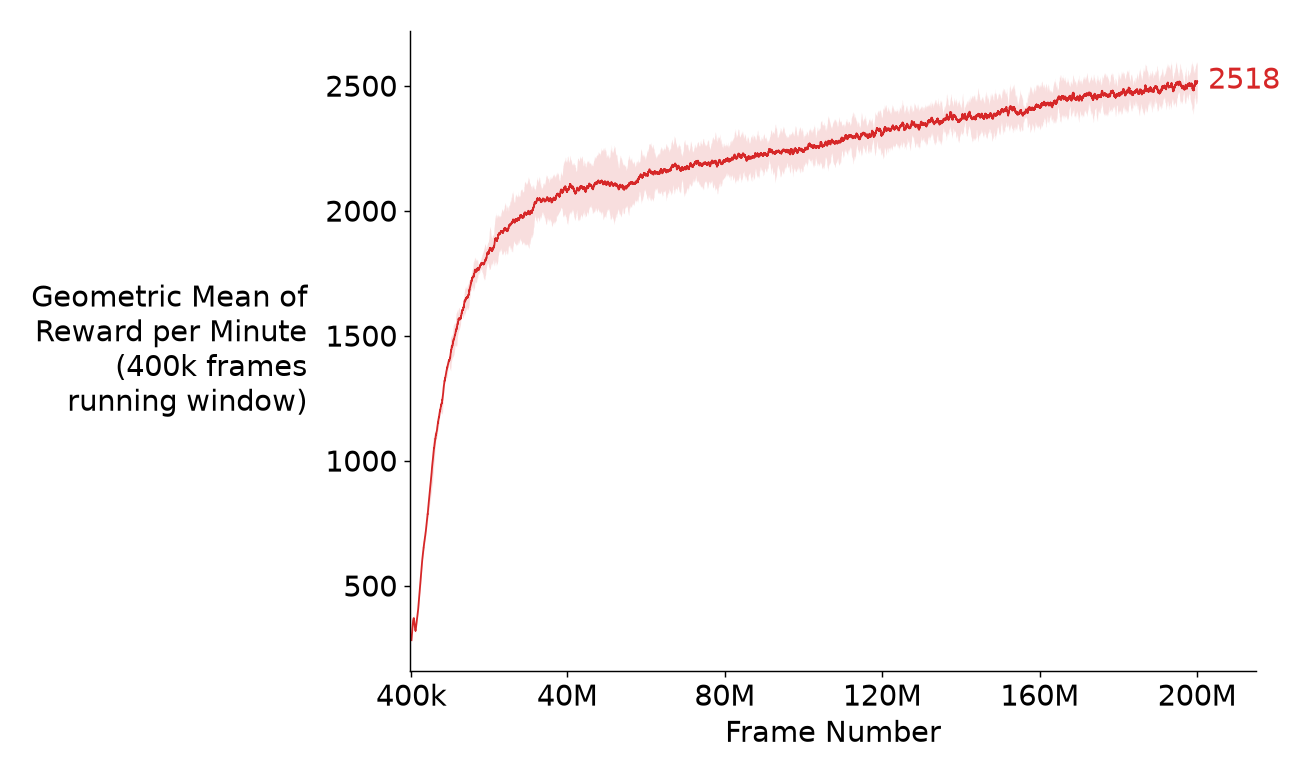}
  \caption{Learning curve of Rainbow for 200M frames on GMAtari.
  The reward per minute in the figure is the geometric mean of the per-seed geometric means. 
  For a single seed, the geometric mean is calculated for the reward per minute across all 32 GMAtari games.
  The shaded region shows the 95\% Student's t confidence interval.
  \label{fig:rainbow_200m}
  The final number, 2518, is the benchmark score of Rainbow on GMAtari at 200M frames of experience.}
  \vspace{-15pt}
\end{figure}

Figure \ref{fig:rainbow_200m} shows the evolution of benchmark score of this Rainbow agent.
The x-axis is the frame number, and the y-axis shows reward per minute for a rolling window of 400k-frame bins.
That is, each point shows the average reward per minute for the previous 400k frames.
The dark-shaded red line shows the reward per minute obtained from a geometric mean of 128 independent runs. 
And the light shaded regions shows the 95\% Student's t confidence interval. 

Figure \ref{fig:rainbow_200m} shows a consistently rising reward per minute. 
The increase in reward per minute slows down after 10M frames.
Nevertheless, the reward per minute continues to increase all the way to 200M frames.
In the final 400k frames, the average reward per minute is 2518.
This means that scores of at least 2518 are attainable in GMAtari.

We used the shorter time horizons of 400k and 2M frames to test multiple preexisting algorithms on GMAtari.
The choice of 400k frames is historical (Kaiser et al., 2020) and corresponds to about 2 hours of gameplay.
This shorter time horizon enables evaluation of preexisting algorithms on GMAtari that were optimized for learning in 400k frames.
The second time horizon, 2M frames, corresponds to about 10 hours of gameplay.
This longer time horizon enables study of the properties of RL algorithms over a time horizon five times longer than the commonly used 400k frames.

\begin{figure}[t]
  \centering
  \includegraphics[width=\linewidth]{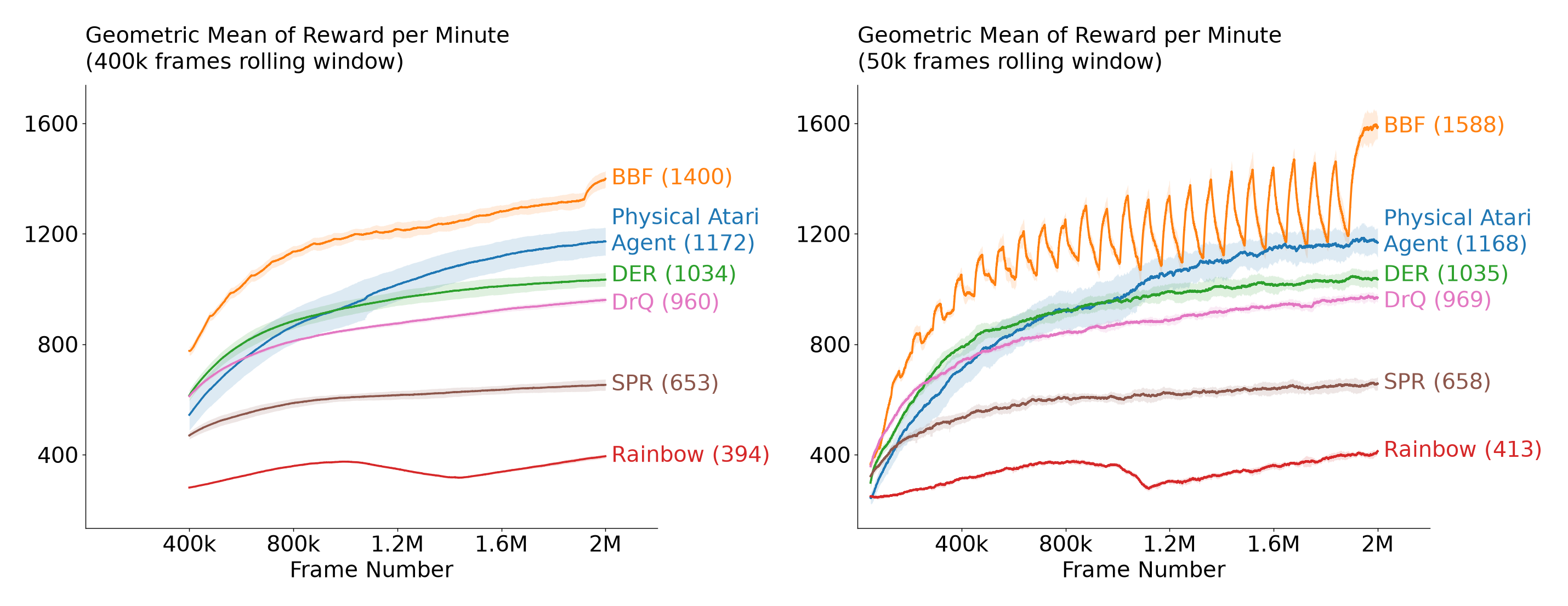}
  \caption{Learning curves of six reinforcement learning algorithms on GMAtari.
  The reward per minute (RPM) is aggregated across seeds and games using a geometric mean.
  The shaded region shows the 95\% Student's t confidence interval.
  The left panel uses a running window of 400k frames to calculate RPM.
  We recommend using this window size for plotting learning curves on GMAtari.
  The numbers in the left panel for each algorithm correspond to their benchmark score at 2M frames, also reported in Table \ref{tab:gm}.
  The right panel uses a running window of 50k frames.
  A smaller running window can sometimes reveal interesting behaviors of algorithms.
  As in this case, the smaller window highlights the sawtooth shape of BBF's learning curve due to its network resets.
  }
  \label{fig:all_2M}
  \vspace{-10pt}
\end{figure}

We tested 6 reinforcement learning algorithms on GMAtari, namely,  
Rainbow, Data-efficient Rainbow~(van Hasselt et al., 2019), DrQ~(Kostrikov et al., 2021), SPR~(Schwarzer et al., 2021), BBF~(Schwarzer et al., 2023), and Physical Atari agent~(Javed et al., 2026).
Several of these algorithms were developed for fast learning.
We chose Rainbow because it is a historically important RL algorithm.
The remaining algorithms have previously achieved strong performance on some Atari games over a 400k-frame horizon and are well suited for evaluation on GMAtari.  The tested implementations were all from the Dopamine GitHub repository, except the last two which come from their own GitHub repositories.
We ran these learning algorithms with their default hyperparameters.
We conducted 30 independent runs per game for 400k frames, and 10 independent runs per game for 2M frames for all 6 algorithms.
Figure \ref{fig:all_2M} and Table \ref{tab:gm} show the benchmark scores of these algorithms.

\begin{table}[b]
    \vspace{-10pt}
  \caption{Various agents on GMAtari.
  The first two columns show benchmark scores at time horizons of 400k frames and 2M frames, respectively.
  To obtain benchmark scores, first the reward per minute over the final 
  400k frames across the 32 games is aggregated using the geometric mean. 
  Then the benchmark score is the geometric mean across seeds (Equation 2). And the confidence interval is from the Student t-distribution (Equation 7).
  The frame rates show how fast each algorithm can run on our internal unoccupied Nvidia B200 GPU and an external H100 provided by Modal.
  The rightmost column shows the cost, in USD, of a single run on each of the 32 games for 400k frames on H100 GPUs provided by Modal on Nov 21st, 2026.
  }
  \label{tab:gm}
  \centering
    \vspace{10pt}
  \begin{tabular}{lllrrrr}
    \toprule
    & \multicolumn{2}{c}{
    Benchmark Score [95\% Confidence Interval]} & \multicolumn{2}{c}{Frame rate} &\\
    \cmidrule(lr){2-3}
    \cmidrule(lr){4-5}
    Agent & 400k frames (30 seeds) & 2M frames (10 seeds) & Internal & External & Cost\\
          &  & & (B200) & (H100) &     \\
    \midrule
    BBF     & \textbf{785} [775,794] & \textbf{1400} [1370,1429]& 96 fps & 82 fps & \$177\\
    Physical Atari & 537 [508,567] & 1172 [1122,1224] & 760 fps & 470 fps& \$32\\
    DER     & 606 [595,617] &  1034 [1010,1059] &  313 fps & 340 fps & \$45\\
    DrQ     & 608 [602,615] &  960 [950,971] &  318 fps & 400 fps & \$38\\
    SPR     & 472 [466,479] &  653 [632, 674] & 54 fps & 61 fps & \$237\\
    Rainbow & 281 [280,283] &  394 [387,402] & 905 fps & 1078 fps & \$16\\
    \bottomrule
  \end{tabular}
\end{table}

Figure \ref{fig:all_2M} shows the evolution of reward per minute in GMAtari of various agents over 2M frames.
The final reward per minute in GMAtari is the geometric mean of per-game reward per minute.
The plot shows reward per minute with rolling windows of 400k- and 50k- frames, respectively.
That is, each point shows the average reward per minute for the previous 400k frames in the left panel and the previous 50k frames in the right panel.

Table \ref{tab:gm} also shows the frame rates for these algorithms on different hardware. One challenge with learning from a single stream of experience is that experiments can take extended durations to complete which slows down the speed of experiment iteration. The algorithms listed vary substantially in their running speed but the majority run faster than real-time (60fps). Faster frame rates yield shorter experiment times and lower cloud compute costs.  This combination provides a productive configuration for iterative experiments, which enables researchers to find better algorithms.

The results in both Figure \ref{fig:all_2M} and Table \ref{tab:gm} are as expected.
Generally, newer algorithms perform better on GMAtari.
DrQ, DER, and SPR have smooth learning curves, where benchmark scores improve over time.
Rainbow's benchmark score drops slightly after 1M frames, but as shown in Figure \ref{fig:rainbow_200m}, over a long horizon of 200M frames, its RPM continues to improve.
Figure \ref{fig:all_2M}'s right panel shows that BBF's learning curve has a sawtooth shape.
The shape comes from BBF resets of the network every 80k frames, except for the final 100k frames.
In terms of cost and run time, SPR and BBF are several times slower and more expensive than other algorithms.

Overall, existing algorithms do well on GMAtari.
In the final 50k frames, BBF has a reward rate of 1588.
This is much higher than every other agent at 2M frames, but it is still much lower than the benchmark score Rainbow achieves at 200M frames (2518).
For future work we recommend reporting benchmark score and confidence interval as in Table \ref{tab:gm} and plot learning curves as shown in left panel of Figure \ref{fig:all_2M}.

Note that these algorithms were run without modification for the new objective (reward rate instead of episodic score) and without retuning algorithm hyperparameters. The results show that the choice of hyperparameters remains important for benchmark score since DER is essentially Rainbow with hyperparameters tuned for faster learning.

\section{Examining Benchmark Efficiency with Multiple Seeds}

In the previous section, for the 400k-frame time horizon, we reported results on GMAtari using 30 independent runs on all 32 games.
However, we have observed that 4 independent runs per game are often sufficient to establish a reliable confidence interval for an agent's benchmark score.
Requiring fewer independent runs enables testing ideas with much less computation, and we have observed rapid progress with GMAtari (Dohare et al., 2027, in preparation).
In this section, we provide mathematical and empirical arguments for using a small number of seeds per-game, across many games, for an overall statistical evaluation.

The main novelty for evaluating algorithms in GMAtari is the use of the geometric mean. 
The geometric mean is equivalent to the arithmetic mean on the log scale.
This arithmetic mean supports the use of statistical tools on the log scale.
On the log scale, the scores of all games are similar, and, more importantly, the variance is far less concentrated in a few games than on the raw scale (see Table \ref{tab:bbf-variance}). We can add scores across games on the log scale without the variance being dominated by games with large scores.

Let $G = 32$ denote the number of games and $S = 4$ the number of seeds.
For game $g \in \{1,\dots,G\}$ and seed $i \in \{1,\dots,S\}$, let
$X_{g,i} = \log(\mathrm{score}_{g,i})$ denote the log-score of an
independent run of the algorithm on game $g$ with seed $i$ over a window of experience $W$ (by default $W=400,000$).
We assume the $G \times S$ runs are mutually independent, and that for each
game $g$ the log-scores are identically distributed across seeds with
\[
\mathrm{E}[X_{g,i}] = \mu_g,
\qquad
\mathrm{Var}(X_{g,i}) = \sigma_g^2 .
\]
The per-seed geometric mean over games is
\[
\mathrm{GM}_i
  = \exp\Big( \frac{1}{G} \sum_{g=1}^{G} X_{g,i} \Big).
\]
Let $s$ denote the grand mean of all $G\times S$ log-scores,
\begin{equation}
\label{eq:grand_mean_log_scores}
s = \frac{1}{G \cdot S} \sum_{g=1}^{G} \sum_{i=1}^{S} X_{g,i}.
\end{equation}
The {\bf benchmark score}, GM, is the geometric mean of the per-seed geometric means,
\begin{equation}
\label{eq:benchmark-score}
\mathrm{GM}
  = \Big( \prod_{i=1}^{S} \mathrm{GM}_i \Big)^{1/S}
  = \exp(s).    
\end{equation}
That is, the geometric mean of the per-seed geometric means equals the
exponential of the grand mean $s$ of all $G\times S = 128$ log-scores.
Note that $s$ estimates $\frac{1}{G}\sum_g \mu_g$.

Let $m_i = \log \mathrm{GM}_i$ denote the mean log-score of seed $i$, so that $s = \frac{1}{S}\sum_{i=1}^{S} m_i$.
Because different seeds correspond to independent runs, the means $m_1,\dots,m_S$ are
independent and identically distributed.
Now consider the variance of the estimator $s$. 
Let $\sigma_m^2$ denote the variance of $m_i$.
From the independence across seeds we get
\begin{equation}
\mathrm{Var}(s) = \frac{\sigma_m^2}{S}.
\end{equation}
We estimate $\sigma_m^2$ by the sample variance of the $S$
per-seed mean log-scores,
\begin{equation}
\label{eq:variance}
\hat{\sigma}_m^2 = \frac{1}{S-1}\sum_{i=1}^{S}\big(m_i - s\big)^2,    
\end{equation}
which gives the standard error estimate
\begin{equation}
\label{eq:se}
\widehat{\mathrm{SE}}(s) = \sqrt{\frac{\hat{\sigma}_m^2}{S}} = \frac{\hat{\sigma}_m}{\sqrt{S}}.
\end{equation}
Both steps require only independence across seeds and finite variance;
there is no requirement on the underlying distributions.

To calculate a confidence interval around $s$, we need information on the
distribution of the $m_i$. 
Each $m_i$ is the average of $G$ independent log-scores with differing distributions.
By the central limit theorem for independent, non-identically distributed summands (Lindeberg, 1922; “Lindeberg’s Condition,” 2026),
$m_i$ is approximately normal provided the total
variance is not dominated by a few games.
From Table~\ref{tab:bbf-variance}, the largest share $\hat\sigma_g^2 / \sum_h \hat\sigma_h^2$ is below $0.25$ for BBF.

Now, to calculate the confidence interval, we use the Student t distribution.
For independent, approximately normal $m_i$, the studentized ratio
$\big(s - \mathrm{E}[s]\big)/\widehat{\mathrm{SE}}(s)$ approximately follows a Student
$t$ distribution (Student, 1908) with $\nu = S-1$ degrees of freedom
($\nu = 3$ for $S = 4$), whose $97.5\%$ quantile is $3.18$.
A $95\%$ confidence interval ($\rho=0.975$) for
$\mathrm{E}[s]$ is therefore
\begin{equation}
\label{eq:ci}
s \pm t_{\rho,S-1} \; \widehat{\mathrm{SE}}(s).
\end{equation}
Evaluating for $S=4$, $t_{\rho,S-1}=3.182$, for $S=10$, $t_{\rho,S-1}=2.262$ and for $S=30$, $t_{\rho,S-1}=2.045$.

The 95\% Student's t confidence interval around the benchmark score (Equation \ref{eq:benchmark-score}) is obtained by exponentiating the interval in Equation \ref{eq:ci}, i.e.,
\begin{equation}
\label{eq:benchmark_score_ci}
[\exp(s - t_{\rho,S-1} \; \widehat{\mathrm{SE}}), \exp(s + t_{\rho,S-1} \; \widehat{\mathrm{SE}})].
\end{equation}

The key assumption for treating $s$ as approximately normal was that the total variance is not dominated by a few games.
The mean per-game log-scores, $\mu_g$, of BBF and its variance, $\sigma_g^2$, is shown in Table \ref{tab:bbf-variance}.
The table also shows the mean per-game raw-scores of BBF and its variance.

On the raw scale, two high-scoring games (Road Runner and Crazy Climber) dominate the variance, contributing $71.7\%$ of the total variance. 
The other 21 games each account for less than $0.5\%$ of the variance.
Moreover, the share of variance is effectively 0 for the 15 lowest games. 
However, on the log scale, the variance contributions are not heavily skewed. 
This variance distribution suggests that it is reasonable to approximate the distribution of $m_i$ as normal.

\begin{table}
  \caption{Per-game seed variance for BBF on GMAtari (30 seeds) where score is reward per minute over $400{,}000$ frames.
  We report variance for both raw-score and log-score, along with each game's share of the total variance.
  In the raw scale, the variance is dominated by the games with the largest
  scores. 
  Road Runner and Crazy Climber together contribute $71.7\%$ of the variance.
  On the other hand, in the log scale, the variance is spread across many games and variance distribution is far less skewed than on the raw scale.
  }
  \vspace{5pt}
  \label{tab:bbf-variance}
  \centering
  \begin{tabular}{lrrrrr}
    \toprule
    & & \multicolumn{2}{c}{Raw score} & \multicolumn{2}{c}{Log score} \\
    \cmidrule(lr){3-4} \cmidrule(lr){5-6}
    Game & Mean raw score & Variance & Share & Variance & Share \\
    \midrule
    road\_runner     & 14149.2 & 7,157,108.8 & \textbf{46.7}\% & 0.0399 &  3.5\% \\
    crazy\_climber   &  6964.4 & 3,840,926.5 & \textbf{25.0}\% & 0.0874 &  7.7\% \\
    battle\_zone     &  7380.0 & 1,094,689.9 &  7.1\% & 0.0199 &  1.8\% \\
    yars\_revenge    &  5291.0 & 1,061,771.7 &  6.9\% & 0.0420 &  3.7\% \\
    kung\_fu\_master &  3340.7 &   788,804.7 &  5.1\% & 0.0790 &  7.0\% \\
    defender         &  3558.1 &   525,095.8 &  3.4\% & 0.0402 &  3.5\% \\
    krull            &  3722.1 &   174,885.8 &  1.1\% & 0.0132 &  1.2\% \\
    chopper\_command &  1757.7 &   168,438.2 &  1.1\% & 0.0482 &  4.2\% \\
    kangaroo         &  1333.5 &   126,230.7 &  0.8\% & 0.1097 &  9.7\% \\
    up\_n\_down      &  2042.5 &   123,817.1 &  0.8\% & 0.0265 &  2.3\% \\
    hero             &  1258.1 &    91,189.1 &  0.6\% & 0.0541 &  4.8\% \\
    qbert            &  1031.9 &    57,938.6 &  0.4\% & 0.0487 &  4.3\% \\
    centipede        &  5017.5 &    48,186.3 &  0.3\% & 0.0019 &  0.2\% \\
    time\_pilot      &  1713.2 &    18,000.4 &  0.1\% & 0.0062 &  0.5\% \\
    asterix          &  1477.0 &    13,520.2 &  0.1\% & 0.0065 &  0.6\% \\
    phoenix          &   870.3 &    11,598.6 &  0.1\% & 0.0147 &  1.3\% \\
    gopher           &   537.9 &    10,874.8 &  0.1\% & 0.0391 &  3.4\% \\
    ms\_pacman       &  1499.3 &     7,313.2 &  0.0\% & 0.0032 &  0.3\% \\
    bank\_heist      &   159.5 &     6,774.1 &  0.0\% & 0.2697 & \textbf{23.8}\% \\
    alien            &   974.3 &     3,688.9 &  0.0\% & 0.0035 &  0.3\% \\
    jamesbond        &   197.2 &     3,226.5 &  0.0\% & 0.0665 &  5.9\% \\
    demon\_attack    &   338.4 &     1,669.9 &  0.0\% & 0.0141 &  1.2\% \\
    beam\_rider      &   728.4 &     1,206.4 &  0.0\% & 0.0023 &  0.2\% \\
    name\_this\_game &  1061.1 &     1,077.7 &  0.0\% & 0.0010 &  0.1\% \\
    seaquest         &   309.7 &     1,058.1 &  0.0\% & 0.0107 &  0.9\% \\
    berzerk          &   583.0 &     1,011.1 &  0.0\% & 0.0030 &  0.3\% \\
    assault          &   668.8 &       861.1 &  0.0\% & 0.0019 &  0.2\% \\
    space\_invaders  &   489.8 &       168.7 &  0.0\% & 0.0007 &  0.1\% \\
    amidar           &   110.6 &       106.2 &  0.0\% & 0.0081 &  0.7\% \\
    breakout         &    42.9 &        48.0 &  0.0\% & 0.0243 &  2.1\% \\
    bowling          &    11.7 &         6.4 &  0.0\% & 0.0384 &  3.4\% \\
    robotank         &     3.0 &         0.1 &  0.0\% & 0.0097 &  0.9\% \\
    \midrule
    Total            &         & 15,341,293  & 100\%  & 1.1346 & 100\%  \\
    \bottomrule
  \end{tabular}
\end{table}

Next, we examine the scores from the BBF experiment to get an intuition for the scale and variance of geometric mean on GMAtari.
The experiment had $S=30$ independent runs of BBF on all 32 GMAtari games.
The grand mean of all $32 \times 30$ log-scores as calculated by Equation \ref{eq:grand_mean_log_scores} is $s=6.6655$, corresponding to a raw score of $\exp(s)=785$.
For these 30 independent per-game runs, the sample variance of the per-seed mean log-scores given by Equation \ref{eq:variance} is $0.001034$.
Equation 5 then gives the standard error of $s$ as $0.005872$.

We now use this standard error to compute a confidence interval.
For a Student t distribution with $\nu=S-1=29$ degrees of freedom, the 97.5\% quantile is 2.045.
Thus, the 95\% Student's $t$ confidence interval given by Equation \ref{eq:ci} is
$s \pm 2.045 \times \widehat{\mathrm{SE}}(s) = 6.6655 \pm 0.0120 = [6.6535,\ 6.6775]$.
Exponentiating gives $[775,\ 794]$ on the raw scale, which corresponds to $1.2\%$ around the GM of $785$.

We can also calculate a bootstrapped confidence interval for the collection of $32\times 30$ log scores for BBF.
We do so by sampling 30 indices from {1,…,30} with replacement and taking the corresponding log-scores, and then repeat for each game g independently.
This gives one estimate of the grand mean of log-scores (Equation \ref{eq:grand_mean_log_scores}).
Repeating this process $10{,}000$ times gives a distribution of the grand mean. 
Finally, the $2.5^{th}$ and $97.5^{th}$ percentiles of this distribution are $6.6536$ and $6.6772$.  
Exponentiating this interval gives $[775, 794]$.
This bootstrapped confidence interval strongly agrees with the Student's t confidence interval, as expected for 30 seeds.

Next, we test empirically if the 95\% confidence interval obtained from 4 seeds actually captures the true geometric mean.
The true geometric mean is unknown, however we can use the 30 seed geometric mean of $785$ as an estimate of the true geometric mean.
To test if 4 seeds capture the 30 seed geometric mean, we calculated the confidence interval for 4 seeds using Equation \ref{eq:benchmark_score_ci} ($\exp([s - 3.18 \times \widehat{\mathrm{SE}}, s + 3.18 \times  \widehat{\mathrm{SE}}])$) and then checked if it contained the 30 seed geometric mean of $785$.
We subsampled 4 seeds from the 30 seeds 10000 times, and 96.9\% of the time, the calculated confidence interval $\exp([s - 3.18\times \widehat{\mathrm{SE}}, s + 3.18 \times \widehat{\mathrm{SE}}])$ contained $785$.
This suggests 4 seeds are sufficient to estimate a confidence interval for BBF on GMAtari. 
For reference, the average $\widehat{\mathrm{SE}}$ was $0.01512$, so the 4-seed confidence intervals had a half-width of about $\exp(3.18 \times \widehat{\mathrm{SE}}) - 1 \approx 4.9\%$.

We applied the same test to assess the effectiveness of Equation \ref{eq:benchmark_score_ci}'s confidence interval across all algorithms presented in Table \ref{tab:gm}.
The 30-seed geometric means for all the algorithms are presented in the second column of Table 2.
We found that for Rainbow, SPR, DrQ, DER, and the Physical Atari agent, the 30-seed geometric mean fell within the 4-seed confidence interval 95.1\%, 96\%, 98.2\%, 96.1\%, and 93.9\% of the time, respectively.
This means that for four out of the five algorithms, Equation \ref{eq:benchmark_score_ci} gave an appropriate confidence interval.
However, for the Physical Atari agent, the confidence interval provided by Equation \ref{eq:benchmark_score_ci} was slightly too tight.

Four seeds provide an appropriate 95\% confidence interval for five of the six algorithms.
However, it can sometimes be too tight, as for the Physical Atari agent.
We recommend 4 seeds per-game for internal evaluation, but for scientific publications, a larger number of seeds per-game (at least 10) is preferable to give readers confidence in the reproducibility of the results. 
We have focused on one manner of using a low-variance aggregate benchmark score for internal development and public sharing, but further considerations on reporting other statistical results in deep reinforcement learning are available in the literature (Henderson et al., 2018, Colas et al., 2018, Patterson et al., 2024).

\section{Benchmark Review and Future Directions}
Learning efficiently from a single stream of experience is a core challenge problem for RL algorithms.
This manuscript introduced GMAtari, a benchmark designed to accelerate research towards this challenge.
The benchmark builds on the success of using Atari games, but revises several past design choices.
GMAtari uses a benchmark harness to separate the agent from environment, evaluation, and logging.
This separation standardizes the evaluation of agents.
An agent's score on a given game is defined as the average reward per minute.
The benchmark harness aggregates scores across 32 games using a geometric mean to reduce variance and improve the reliability of results.
Figure \ref{fig:all_2M} and Table \ref{tab:gm} show how results can be reported on GMAtari.
We focus the benchmark on the initial phase of learning, setting the time horizons at 400k and 2M frames of experience. 
These experience thresholds are adequate to provide both clear indications of learning progress and fast experiment iteration.
During algorithmic development, our results indicate that 4 seeds per game can give a reliable confidence interval for an agent's benchmark score.
However for peer reviewed work, we still recommend at least 10 seeds per game. 
We expect many advances are still to come from better function approximation architectures and optimization algorithms for RL. 

The GMAtari benchmark has a focus on learning efficiently without prior knowledge and with this focus we have left two relevant related research problems unaddressed: exploration and continual learning.
GMAtari is focused on games where obtaining initial informative rewards is not difficult.
It does not include hard exploration games like Pitfall and Montezuma's Revenge.
GMAtari will help to develop algorithms that learn quickly once there is relevant feedback, but it does not highlight issues in exploration.
A second research problem is learning efficiently after the agent has already learned about some facets of its world.  This ability to learn new abilities by leveraging past experience is the central question of continual learning.  The GMAtari benchmark does not address this problem directly, but the harness is also designed to support the pursuit of this research by allowing one agent to experience games in sequence.

\section*{Acknowledgements}
We thank Khurram Javed, Richard S. Sutton, and Marlos Machado for their feedback on the benchmark design and J. Fernando Hernandez-Garcia for his feedback on a previous draft of this paper. 

\section*{References}

\medskip
{
\small
Agarwal, R., Schwarzer, M., Castro, P. S., Courville, A. C., \& Bellemare, M. (2021). Deep Reinforcement Learning at the Edge of the Statistical Precipice. \textit{Advances in Neural Information Processing Systems 34}, 29304-29320.

Badia, A. P., Piot, B., Kapturowski, S., Sprechmann, P., Vitvitskyi, A., Guo, Z. D., \& Blundell, C. (2020). Agent57: Outperforming the Atari Human Benchmark. In \textit{37th International Conference on Machine Learning}, 507-517.

Bellemare, M. G., Naddaf, Y., Veness, J., \& Bowling, M. (2013). The Arcade Learning Environment: An Evaluation Platform for General Agents. \textit{Journal of Artificial Intelligence Research}, \textbf{47}, 253-279.

Brockman, G., Cheung, V., Pettersson, L., Schneider, J., Schulman, J., Tang, J., \& Zaremba, W. (2016). OpenAI Gym. Preprint at \url{https://arxiv.org/abs/1606.01540}.

Brown, T., Mann, B., Ryder, N., Subbiah, M., Kaplan, J. D., Dhariwal, P., ... \& Amodei, D. (2020). Language Models are Few-shot Learners. \textit{Advances in Neural Information Processing Systems 33}, 1877-1901.

Castro, P. S., Moitra, S., Gelada, C., Kumar, S., \& Bellemare, M. G. (2018). Dopamine: A Research Framework for Deep Reinforcement Learning. Preprint at \url{https://arxiv.org/pdf/1812.06110}.

Colas, C., Sigaud, O., \& Oudeyer, P. Y. (2018). How Many Random Seeds? Statistical Power Analysis in Deep Reinforcement Learning Experiments. Preprint at \url{https://arxiv.org/pdf/1806.08295}.

Deng, J., Dong, W., Socher, R., Li, L. J., Li, K., \& Fei-Fei, L. (2009). ImageNet: A Large-Scale Hierarchical Image Database. In \textit{IEEE Conference on Computer Vision and Pattern Recognition}, 248-255.

Dohare, S., Kennickell, G., Asabor, R., Modayil, J., \& Carmack, J. (2027). In preparation. 

Henderson, P., Islam, R., Bachman, P., Pineau, J., Precup, D., \& Meger, D. (2018). Deep Reinforcement Learning That Matters. \textit{In Proceedings of the AAAI Conference on Artificial Intelligence Volume 32}, 3207–3214.

Hessel, M., Modayil, J., Van Hasselt, H., Schaul, T., Ostrovski, G., Dabney, W., ... \& Silver, D. (2018). Rainbow: Combining Improvements in Deep Reinforcement Learning. \textit{In Proceedings of the AAAI Conference on Artificial Intelligence Volume 32}, 3215-3222.

Javed, K., Modayil, J., Kennickell, G., Sutton, R. S., \& Carmack, J. (2026). Physical Atari: A Robust and Accessible Platform for Real-time Reinforcement Learning on Robots. \textit{Reinforcement Learning Journal}, \textbf{7}.

Kaiser, L., Babaeizadeh, M., Milos, P., Osinski, B., Campbell, R. H., Czechowski, K., ... \& Michalewski, H. (2020). Model-based Reinforcement Learning for Atari. In \textit{8th International Conference on Learning Representations}.

Kostrikov, I., Yarats, D., \& Fergus, R. (2021). Image Augmentation is All You Need: Regularizing Deep Reinforcement Learning From Pixels. In \textit{9th International Conference on Learning Representations}.

Lindeberg, J. W. (1922). Eine neue Herleitung des Exponentialgesetzes in der Wahrscheinlichkeitsrechnung. \textit{Mathematische Zeitschrift}, \textbf{15}(1), 211–225.

Lindeberg’s condition. (2026). In Wikipedia. Retrieved November 19, 2026, from \url{https://en.wikipedia.org/w/index.php?title=Lindeberg%27s_condition&oldid=1294985057}

Machado, M. C., Bellemare, M. G., Talvitie, E., Veness, J., Hausknecht, M., \& Bowling, M. (2018). Revisiting the Arcade Learning Environment: Evaluation Protocols and Open Problems for General Agents. \textit{Journal of Artificial Intelligence Research}, \textbf{61}, 523-562.

Mnih, V., Kavukcuoglu, K., Silver, D., Rusu, A. A., Veness, J., Bellemare, M. G., ... \& Hassabis, D. (2015). Human-level Control Through Deep Reinforcement Learning. \textit{Nature}, \textbf{518}(7540), 529-533.

Patterson, A., Neumann, S., White, M., \& White, A. (2024). Empirical Design in Reinforcement Learning. \textit{Journal of Machine Learning Research}, \textbf{25}(318), 1-63.

Raffin, A., Hill, A., Gleave, A., Kanervisto, A., Ernestus, M., \& Dormann, N. (2021). Stable-Baselines3: Reliable Reinforcement Learning Implementations. \textit{Journal of Machine Learning Research}, \textbf{22}(268), 1-8.

Schwarzer, M., Anand, A., Goel, R., Hjelm, R. D., Courville, A., \& Bachman, P. (2021). Data-efficient Reinforcement Learning with Self-predictive Representations. In \textit{9th International Conference on Learning Representations}.

Schwarzer, M., Ceron, J. S. O., Courville, A., Bellemare, M. G., Agarwal, R., \& Castro, P. S. (2023). Bigger, Better, Faster: Human-Level Atari with Human-Level Efficiency. \textit{Proceedings of the 40th International Conference on Machine Learning}, 30365-30380.

Student. (1908). The Probable Error of a Mean. \textit{Biometrika}, \textbf{6}(1), 1–25.

Sutton, R. S., \& Barto, A. G. (2018). \textit{Reinforcement Learning: An Introduction}. Cambridge: MIT Press.

Tanner, B. and White, A. (2009). RL-Glue: Language-Independent Software for Reinforcement-Learning Experiments. \textit{Journal of Machine Learning Research}, \textbf{10}, 2133--2136. 

Tassa, Y., Doron, Y., Muldal, A., Erez, T., Li, Y., Casas, D. D. L., ... \& Riedmiller, M. (2018). DeepMind Control Suite. Preprint at \url{https://arxiv.org/abs/1801.00690}.

Toromanoff, M., Wirbel, E., \& Moutarde, F. (2019). Is Deep Reinforcement Learning Really Superhuman on Atari? Leveling the Playing Field. Preprint at \url{https://arxiv.org/abs/1908.04683}.

Towers, M., Kwiatkowski, A., Balis, J., De Cola, G., Deleu, T., Goulão, M., ... \& Younis, O. G. (2025). Gymnasium: A Standard Interface for Reinforcement Learning Environments. \textit{Advances in Neural Information Processing Systems 38}, 163114-163129.

Van Hasselt, H. P., Hessel, M., \& Aslanides, J. (2019). When to use Parametric Models in Reinforcement Learning? \textit{Advances in Neural Information Processing Systems 32}, 14345-14356.

}

\end{document}